%% file: main.tex
\documentclass[letterpaper]{article}
\usepackage{aaai2027}
\usepackage[hyphens]{url}
\usepackage{graphicx}
\usepackage{natbib}
\usepackage{caption}
\usepackage{amsmath}
\usepackage{amssymb}
\usepackage{booktabs}
\usepackage{multirow}
\usepackage{xcolor}

\graphicspath{{figures/}}
\newcommand{\cln}{\mathrm{clean}}
\newcommand{\cor}{\mathrm{corrupt}}

\title{Look Then Write: How Attention Heads Turn Temporal Evidence\\
into Decisions in Vision-Language Models}

\author{
    Qirui Chen\textsuperscript{\rm 1},
    Jie Zhao\textsuperscript{\rm 2}\corresponding,
    Si Chen\textsuperscript{\rm 1},
    Ruiqing Yang\textsuperscript{\rm 1},
    Jingxian Shuai\textsuperscript{\rm 1},
    Tao Fu\textsuperscript{\rm 1},\\
    Xin Liu\textsuperscript{\rm 1},
    Feng Tang\textsuperscript{\rm 1},
    Shuangwu Chen\textsuperscript{\rm 1}\corresponding,
    Xiaobin Tan\textsuperscript{\rm 1},
    Jian Yang\textsuperscript{\rm 1}
}
\affiliations{
    \textsuperscript{\rm 1}University of Science and Technology of China\\
    \textsuperscript{\rm 2}Hefei University of Technology\\
    chenqirui@mail.ustc.edu.cn, jzhaoch@hfut.edu.cn, chensw@ustc.edu.cn
}

\begin{document}
\maketitle

\begin{abstract}
\input{sections/00_abstract}
\end{abstract}

\input{sections/01_intro}
\input{sections/06_related}
\input{sections/02_framework}
\input{sections/03_populations}
\input{sections/04_bridge}
\input{sections/05_control}
\input{sections/07_discussion}

\section*{Acknowledgments}
This work was supported by the Anhui Provincial Science and Technology Innovation Key Research Program (202523j08050016).

{\small
\bibliography{references}
}

\end{document}

%% file: sections/00_abstract.tex
Vision-language models increasingly power visual agents, video search, and multimodal assistants. These downstream tasks rely on a basic ability to recognize temporal order, yet a model can attend directly to the right event and still make the wrong judgment. Explaining such decisions therefore requires tracing both where a model looks and how that evidence becomes an answer. To separate these stages, we construct counterfactual video pairs that reverse temporal order while keeping the same sampled frames, intervening independently on each attention head's query--key (QK) read and output--value (OV) write pathways. Across three vision-language models with distinct temporal encodings and two temporal benchmarks, this decomposition reveals separate look and write head populations whose causal roles persist on held-out videos. Moreover, these populations act in sequence: when look heads are perturbed, restoring mixed values at strictly later write heads recovers more answer margin than same-layer random controls, while injecting look-induced shifts at those heads into clean runs directly weakens correct answers. Finally, fixed write directions steer held-out decisions across the boundary, yet action and option-swapping controls show that they act in displayed-option coordinates rather than encoding the earlier event alone. Together, these findings show that temporal decisions unfold in order, as models first locate evidence and then carry it forward to write the final answer.

%% file: sections/01_intro.tex
\section{Introduction}

Vision-language models increasingly make decisions about how events unfold: which action
happened first, whether one event caused another, and what step comes next in a procedure.
Such reasoning supports video search \citep{frozenintime}, question answering
\citep{videochatgpt,videollava,llavaonevision}, and embodied agents \citep{palme2023}.
Unlike static recognition, temporal judgment requires a model both to locate relevant
events across frames and to turn their ordering into an answer
\citep{star,tempcompass,tvbench}. Yet how a model carries out this transition from
temporal evidence to a final decision remains poorly understood.

\begin{figure}[t]
  \centering
  \includegraphics[width=\columnwidth]{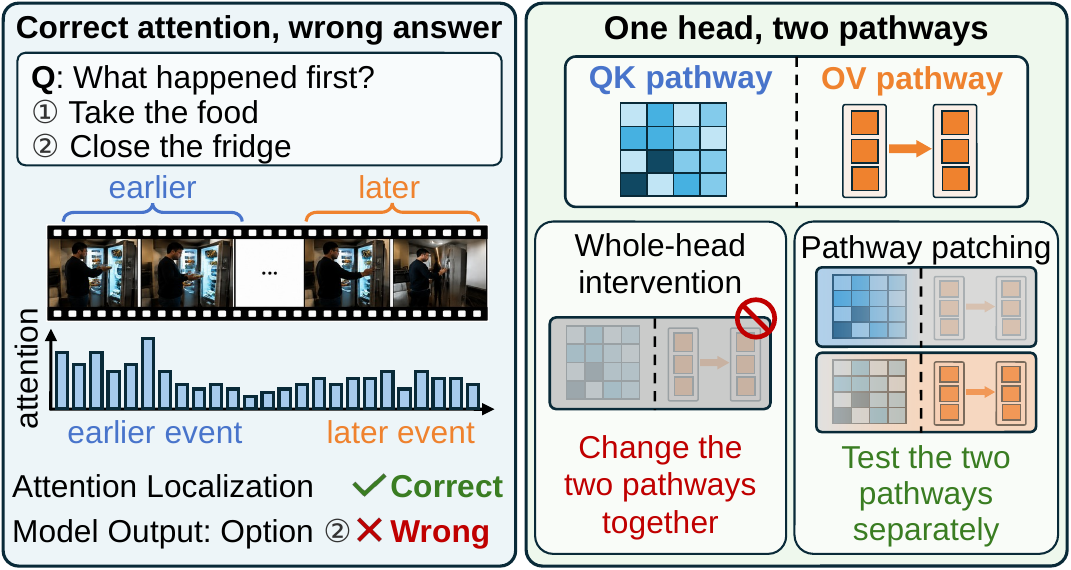}
  \caption{Correct attention, wrong answer.
  Left: the model attends to the earlier event yet selects the later one.
  Right: QK determines where a head looks and OV what it writes, motivating
  pathway-specific interventions.}
  \label{fig:intro}
\end{figure}

A natural assumption is that temporal errors happen when a model fails to attend to the
right frames. Yet Figure~\ref{fig:intro} illustrates a more revealing failure in
Qwen2.5-VL and Qwen3-VL: the attention readout concentrates directly on the annotated
earlier event, while the model still selects the later-event option. By the standard of
attention localization, the model has already found the right temporal evidence, showing
that the error cannot be attributed to missing attention alone. What remains unexplained is how, or
even whether, that attended evidence translates into the final decision.

Existing interpretability methods leave this question unresolved because they largely
treat attention as a single step. Prior work inspects attention weights, masks edges from
the query to video tokens, or prunes whole heads to locate where temporal information
appears \citep{circuitprobe,tgheads,maptheflow,causalitymatters}, while causal tracing
identifies coarse visual components and layers in multimodal models \citep{li2026fcct}.
These tools establish where a model gathers evidence, which is an indispensable first
step. However, treating a head as one indivisible unit conflates two distinct roles:
selecting which frames to read, and writing content that actually shifts the answer. As
long as those two roles remain entangled, knowing where a model looks cannot explain how
that evidence produces a decision.

The key to separating them lies inside the attention head itself
\citep{elhage2021,olsson2022}. As shown on the right of Figure~\ref{fig:intro}, every head
contains two distinct pathways: the query--key (QK) pathway chooses which tokens the head
reads, which we call its look, while the output--value (OV) pathway determines what
the head adds to the residual state at the answer position, which we call its
write. Masking attention edges alters only the look, whereas ablating whole heads
moves look and write together. Intervening on QK and OV separately lets us hold one
pathway fixed while changing the other, separating whether a head matters for evidence
selection or for answer formation. Once those roles are separated, a central question emerges: how does a look signal travel downstream to shape
the final choice?

\begin{figure*}[t]
  \centering
  \includegraphics[width=.99\textwidth]{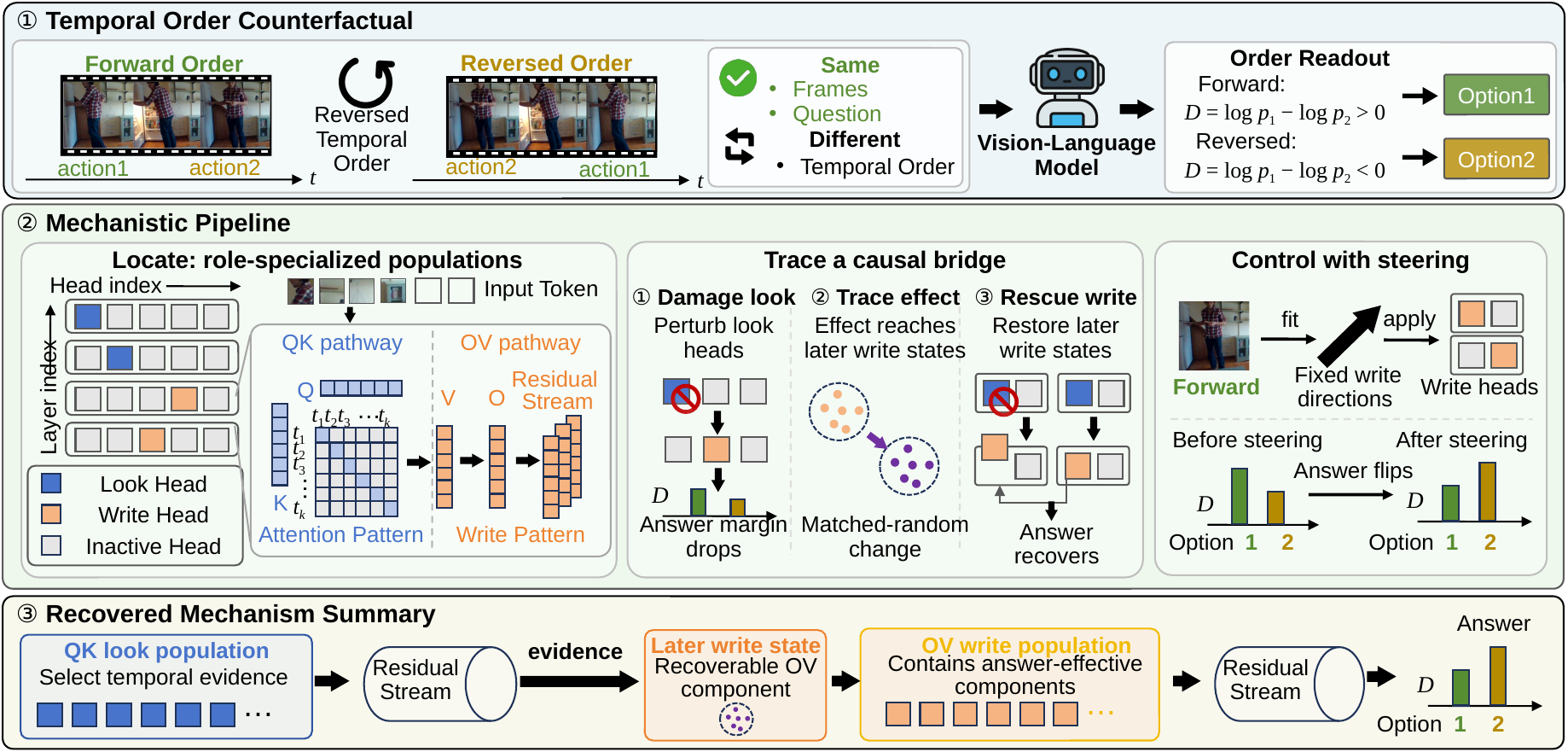}
  \caption{From temporal evidence to answer formation.
  Top: forward and reversed videos preserve sampled frames while changing temporal
  order and the preferred answer. Middle: QK and OV interventions identify look and
  write heads; perturbing the frozen look set tests whether mixed values at later write
  heads can repair the answer. Bottom: later write states carry a recoverable effect of
  temporal evidence selection, while frozen write directions steer held-out answers.}
  \label{fig:pipeline}
\end{figure*}

To investigate this pathway cleanly, we construct counterfactual video pairs that reverse
temporal order while keeping the same sampled frames, isolating temporal ordering from
static frame content. Across Qwen2.5-VL, Qwen3-VL, and InternVL3.5
\citep{qwen25vl,qwen3vl,internvl3} on TVBench and TempCompass \citep{tvbench,tempcompass},
we intervene separately on each head's QK and OV pathways, select candidate heads on
localization videos, and freeze those selections before held-out evaluation. This protocol
uncovers a clear division of labor: heads selected for QK recovery and heads selected for
OV recovery form distinct look and write populations whose preferred
pathways persist on held-out videos. Jointly restoring or corrupting either population
shifts temporal margins far more than same-layer random heads, showing that both causally
affect decisions through their respective pathways.

Establishing two populations, however, does not yet show that they act in sequence. We
therefore keep the frozen look set perturbed and restore clean mixed values at OV-ranked
heads located strictly after every perturbed look head. Across all three models and both
benchmarks, these selected later heads recover substantially more clean answer margin than
same-layer random heads, and fixed per-head directions capture a shared component of that
recovery. Conversely, injecting the look-induced mixed-value shifts at those later write
heads into an otherwise clean run consistently weakens correct answers. Together, recovery
and forward injection trace a directed causal bridge from upstream look heads to
downstream write states.

Finally, we test what write states contribute to held-out decisions without borrowing
paired clean activations. Adding fixed write directions fitted on localization videos
directly to the frozen write heads pushes temporal answer margins across the decision
boundary in every model and benchmark. Yet two targeted controls reveal an important
boundary on this steering. On matched TempCompass action-recognition questions, the same
directions produce comparable margin shifts, and holding a fitted vector unchanged while
swapping the two displayed options reverses its effect on the same event. These write
states therefore carry a reusable answer-forming component expressed in displayed-option
coordinates rather than an isolated representation of the earlier event, clarifying how
attended temporal evidence becomes a concrete choice.

\paragraph{Contributions.}
We make three contributions.
\begin{enumerate}
  \item \textbf{Functional separation.}
  We introduce QK and OV interventions that separate where a head reads from what it writes, revealing distinct populations for evidence selection and answer formation.

  \item \textbf{Downstream transmission.}
  We show that look perturbations are both recoverable at selected later write heads and causally transmitted through them to affect clean answers.

  \item \textbf{Decision control.}
  We show that fixed write directions steer held-out temporal answers, while action and option-swapping controls show they act in displayed-option rather than event-identity coordinates.
\end{enumerate}

%% file: sections/06_related.tex
\section{Related Work}
\label{sec:related}

\paragraph{Temporal reasoning and localization in vision models.}
Vision Transformers model spatiotemporal interactions
\citep{timesformer,vivit}, while multimodal benchmarks evaluate event and temporal
reasoning
\citep{star,mvbench,egoschema,videomme,tempcompass,tvbench,vinoground}.
Recent studies localize temporal computation through attention statistics or edge
interventions
\citep{circuitprobe,tgheads,maptheflow,causalitymatters}.
These methods reveal where evidence is routed, yet whether attention weights faithfully
explain model decisions remains contested
\citep{jain2019,serrano2019,wiegreffe2019,vrp}, motivating our separation of each
head's read and write pathways.

\paragraph{Head interventions and representation control.}
Studies of retrieval, pruning, and grounding identify sparse or specialized heads
\citep{michel2019,voita2019,mmretrievalheads,coreheads}.
VLM-specific causal tracing locates visual constraints across blocks and tokens
\citep{basu2024storage} and computation that affects the answer in later BLIP layers
\citep{palit2023blip}. Other work tracks visual information toward the final token
\citep{neo2024visual} or identifies specialized head roles under semantic corruptions
\citep{golovanevsky2025notice}.
Whole-head interventions jointly change where a head attends and what it contributes
to the residual stream; we instead intervene on these pathways separately.
In parallel, representation steering can control model behavior
\citep{li2023iti,todd2024functionvectors,rimsky2024,kang,cai2025temporalae,opielka2026invariance},
yet steering alone leaves open how attended evidence becomes an answer. We combine
pathway-specific interventions with controlled steering to trace that transition.

\paragraph{Tracing causal pathways.}
Causal tracing and path patching replace internal states to isolate computation
\citep{rome,ioi,pathpatching,acdc,activationpatching}, while causal mediation
measures indirect effects through intervened components \citep{vig2020causal}.
Building on this view, we separate QK and OV pathways within attention heads
\citep{elhage2021,olsson2022,rove} and trace how look perturbations transmit through
and are repaired at strictly later write heads.

%% file: sections/02_framework.tex
\section{Causal Framework for Temporal Order}
\label{sec:framework}

A temporal answer turns frame relations into a candidate preference at the answer
position. Figure~\ref{fig:pipeline} outlines our framework: it pairs order-reversed
videos with the same frames, separates QK read from OV write interventions per head,
and freezes every selection before held-out evaluation.

\paragraph{Paired runs reverse order.}
The test requires questions whose correct answer changes when the same sampled frames are presented in reverse order. TVBench's \texttt{action\_sequence} task asks which of two actions occurred first in a source clip \citep{tvbench}, derived from a STAR Sequence question \citep{star}. TempCompass Event Order asks which of two competing event descriptions matches the video \citep{tempcompass}. We study three models that expose frame order through distinct positional schemes: Qwen2.5-VL-7B uses time-aligned multimodal rotary position embeddings (M-RoPE), Qwen3-VL-4B uses interleaved M-RoPE with textual timestamps, and InternVL3.5-4B encodes ordered image blocks with one-dimensional RoPE \citep{qwen25vl,qwen3vl,internvl3}. Comparing all three tests whether the same look and write organization emerges across temporal encodings. TempCompass action questions serve as a non-ordinal content control, testing whether an intervention changes temporal order rather than generic action preference.

For each source video, we realize order reversal by sampling one set of frames and constructing forward and frame-reversed runs with matched frame counts. Because both benchmarks test pairwise event order, reversing the frame sequence flips which event occurs first and shifts the supported answer from the forward candidate $c_1$ to its alternative $c_2$. We treat the forward run as clean and the reversed run as corrupt. Within each answer rendering, the question and option mapping remain fixed across the pair, and we evaluate both original and swapped option layouts. Frame reversal preserves the sampled visual content while changing temporal order, motion within actions, and frame positions.

We define the semantic answer margin as
\begin{equation}
  D = \log p(c_1) - \log p(c_2),
  \label{eq:margin}
\end{equation}
where $p(c_i)$ is the next-token probability of the option label for $c_i$ at the answer position. We retain only renderings whose unedited margins exceed a fixed buffer
$\tau=0.05$ for TVBench and $0.10$ for TempCompass, in opposite directions:
\begin{equation}
  D_{\mathrm{clean}} > \tau,
  \label{eq:clean-gate}
\end{equation}
\begin{equation}
  D_{\mathrm{corrupt}} < -\tau.
  \label{eq:corrupt-gate}
\end{equation}
Applied before intervention, this bilateral gate retains only cases whose predictions
follow the paired order: identical sampled frames and prompts ensure that single-frame
cues or language priors bias both runs equally and cannot flip the sign, while keeping
all comparisons on one matched set.

\paragraph{Separate QK and OV interventions.}
For head $h$ at the answer position,
\begin{equation}
  a_h=\operatorname{softmax}(q_hK_h^\top/\sqrt{d_h}),
  \label{eq:attention-row}
\end{equation}
\begin{equation}
  u_h=a_hV_h,
  \label{eq:mixed-value}
\end{equation}
\begin{equation}
  z_h=u_hW_O^h.
  \label{eq:head-output}
\end{equation}
The QK pathway determines the attention row $a_h$ and therefore where the head reads; we call this its look. Given a fixed attention pattern, the OV pathway determines the value content mixed into $u_h$ and projected via $W_O^h$ into the residual stream; we call this its write. Separating the two pathways lets us change where a head reads while holding its value content fixed, or change its value content while preserving its attention pattern. Because $u_h$ is head $h$'s pre-projection contribution, patching $a_h$ or $V_h$ isolates its read or write role.

Starting from the corrupt run, QK restoration evaluates
$a_h^{\cln}V_h^{\cor}$, while OV restoration evaluates
$a_h^{\cor}V_h^{\cln}$. Each intervention therefore restores one pathway while
keeping the other in its corrupt state. If $D_m(h)$ is the answer margin after
restoring pathway $m\in\{\mathrm{QK},\mathrm{OV}\}$ at head $h$, we report
\begin{equation}
  \operatorname{rec}_m(h)
  =
  \frac{D_m(h)-D_{\cor}}{D_{\cln}-D_{\cor}},
  \label{eq:pathway-recovery}
\end{equation}
where zero leaves the corrupt margin unchanged and one recovers the clean margin.

\paragraph{Selections are frozen before held-out evaluation.}
To test whether selected heads reflect stable functions rather than properties of the
localization videos, we use a 1:1 source-level localization/held-out split within each
model and benchmark setting. All forward and reversed runs and answer renderings from
the same source remain in one partition. On the localization set, we rank each decoder
head separately by mean QK and OV recovery, use the highest-ranked heads to define the
look and write sets, and fit the write directions. For the downstream transmission tests in Section~\ref{sec:bridge}, we likewise freeze a separate depth-restricted ranking so that every receiver head lies strictly after all perturbed look heads. All selections, rankings, and fitted directions are frozen before held-out evaluation. As a control, we intervene on the same number of
same-layer random heads. After gating, Qwen2.5-VL, Qwen3-VL, and InternVL3.5 retain 126,
159, and 222 sources, respectively.

%% file: sections/03_populations.tex
\section{Identifying Look and Write Heads}
\label{sec:populations}

\begin{figure}[t]
\centering
\includegraphics[width=.92\columnwidth]{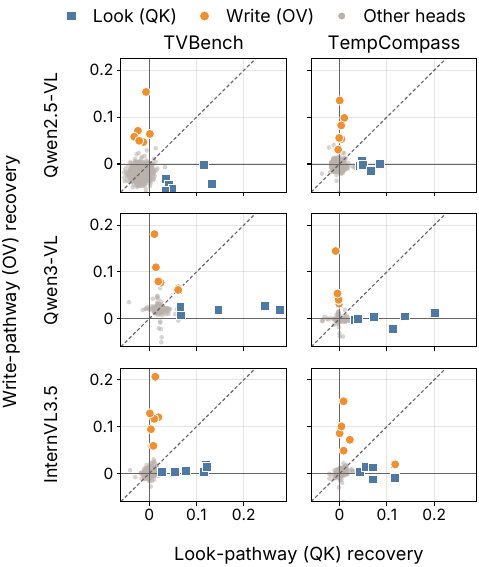}
\caption{Held-out recovery under QK and OV pathway patching.
Colors distinguish QK-selected, OV-selected, and other heads; the diagonal denotes
equal pathway recovery.}
\label{fig:landscape}
\end{figure}

Before asking how temporal evidence flows across layers, we first test whether evidence
selection and answer formation separate into distinct head populations. Using our frozen
protocol, we identify look and write heads by QK- and OV-pathway recovery and evaluate
them on held-out videos.

\paragraph{Selected roles persist on held-out videos.}
Let $\mathcal{H}$ denote all decoder heads. On the localization set, we define
\begin{equation}
  \mathcal{L}_k
  =
  \operatorname*{TopK}_{h\in\mathcal{H}}
  \overline{\mathrm{rec}}_{\mathrm{QK}}^{\mathrm{loc}}(h),
  \qquad
  \mathcal{W}_k
  =
  \operatorname*{TopK}_{h\in\mathcal{H}}
  \overline{\mathrm{rec}}_{\mathrm{OV}}^{\mathrm{loc}}(h),
  \label{eq:head-selection}
\end{equation}
where the bar averages over localization sources. Thus $\mathcal{L}_k$ and $\mathcal{W}_k$ are the top-$k$ look and write sets ranked by mean QK and OV recovery ($k=6$ here); they are pathway roles rather than exclusive head types, sharing one head in two settings and none in four.

On the source-disjoint held-out set, we apply both QK- and OV-pathway patches to each frozen set. Figure~\ref{fig:landscape} shows that QK-selected heads ($\mathcal{L}_6$) cluster below the diagonal with stronger QK than OV recovery, whereas OV-selected heads ($\mathcal{W}_6$) lie above the diagonal with stronger OV than QK recovery across all six model--benchmark settings. The frozen sets therefore retain opposite pathway preferences beyond the sources used for selection. The same separation holds across all three positional schemes and tested prefix sizes, showing that QK and OV roles are not tied to one encoding. Within each model, top heads also overlap substantially across TVBench and TempCompass, reflecting stable components rather than benchmark-specific artifacts.

\paragraph{The selected heads affect temporal answers.}
Single-head patching reveals opposite pathway preferences, yet attention heads often act redundantly or compensate for one another \citep{michel2019,voita2019,ioi}. To test whether these populations genuinely drive temporal decisions, we intervene on each selected set as a group. Starting from a corrupt run, we restore the clean QK attention patterns of $\mathcal{L}_6$ or the clean OV content of $\mathcal{W}_6$, and measure the recovery of the clean answer margin. Starting from a clean run, we replace the same states with their corrupt counterparts and measure the resulting margin drop. Each control uses six same-layer random heads. Recovery from the corrupt run tests whether the selected pathways are sufficient to repair the decision, whereas damage in the clean run tests whether the original decision depends on them.

\begin{figure}[t]
\centering
\includegraphics[width=.98\columnwidth]{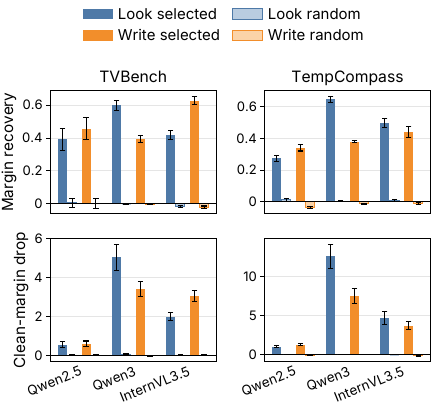}
\caption{Selected heads outperform same-layer random heads.
Top: recovery from corrupt runs. Bottom: clean-margin drop. Whiskers show $95\%$
source-bootstrap intervals.}
\label{fig:joint}
\end{figure}

Figure~\ref{fig:joint} shows that restoring either selected set recovers more of the clean answer margin than its control, and corrupting either set causes a larger clean-margin drop. Both sets therefore causally affect temporal decisions through their respective pathways. Showing that both populations matter individually, however, does not establish an ordered dependency; the next section therefore tests whether perturbing look heads propagates into strictly later write states.

%% file: sections/04_bridge.tex
\begin{figure}[t]
\centering
\includegraphics[width=.98\columnwidth]{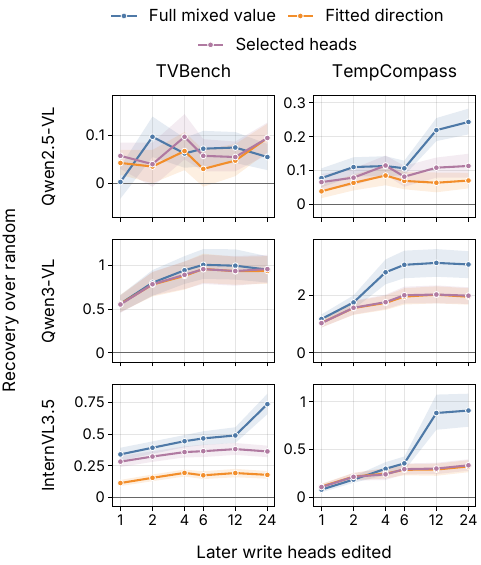}
\caption{Answer-margin recovery over same-layer random heads.
Curves show answer-margin differences with $95\%$ source-bootstrap bands.
Blue compares full mixed-value restoration at selected and same-layer random heads;
orange fitted and same-norm random directions; purple the fitted direction at
selected and same-layer random heads.}
\label{fig:write-state}
\end{figure}

\section{Look Effects Reach Later Write Heads}
\label{sec:bridge}

If temporal decisions unfold in sequence, disrupting upstream look heads should leave a causal footprint at downstream write heads. We test this first via downstream recovery and then via direct forward transmission into clean runs. Let $\mathcal{L}$ be $\mathcal{L}_6$ with any overlap with $\mathcal{W}_6$ removed; starting from a clean run, we replace each head's QK pattern in $\mathcal{L}$ with its corrupt-run pattern while keeping clean values, ensuring disjoint senders and receivers.

\paragraph{Later write heads recover part of the lost margin.}
Because $\mathcal{W}_6$ imposes no depth constraint, we rank heads outside $\mathcal{L}_6$ by mean localization OV recovery and keep only those strictly after every head in $\mathcal{L}$. We freeze this depth-restricted ranking and evaluate its top-$k$ prefixes $\mathcal{R}_k$ ($k\in\{1,2,4,6,12,24\}$) while keeping the look perturbation active. Restoring each selected head's full clean mixed value $u_h^{\cln}=a_h^{\cln}V_h^{\cln}$ at the answer position against restoring the same number of heads in identical layers yields
\begin{equation}
  \Delta_{\mathrm{full}}(k)
  =
  D_{\mathrm{full}}^{\mathrm{sel}}(k)
  -
  D_{\mathrm{full}}^{\mathrm{rand}}(k).
  \label{eq:full-recovery-over-random}
\end{equation}
A positive value indicates greater recovery than same-layer random heads, holding layer depth fixed so the comparison isolates which specific heads carry the signal rather than how late they appear. Because every head in $\mathcal{R}_k$ lies strictly downstream of the perturbed look set, this gain cannot arise from editing the perturbed heads themselves. In Figure~\ref{fig:write-state}, the blue curves stay positive throughout and outperform random controls at $k=24$ in every setting.

\paragraph{A fixed direction captures a shared component.}
Because full restoration imports each video's paired clean mixed value, we test whether a shared direction transfers across videos by fitting per-head directions on localization data:
\begin{equation}
  d_h
  =
  \mathbb{E}_{\mathrm{loc}}
  \left[
    a_h^{\cor}
    \left(
      V_h^{\cln}-V_h^{\cor}
    \right)
  \right].
  \label{eq:write-direction}
\end{equation}
We normalize each direction to unit norm $\hat d_h$, freeze both directions and sites, and during a look-perturbed run restore only the component along $\hat d_h$:
\begin{equation}
  u_h^{\mathrm{axis}}
  =
  u_h^{\mathrm{pert}}
  +
  \hat d_h\hat d_h^\top
  \left(
    u_h^{\cln}-u_h^{\mathrm{pert}}
  \right).
  \label{eq:write-axis}
\end{equation}
In Figure~\ref{fig:write-state}, the orange curves compare the fitted direction with a same-norm random direction at the selected heads to test whether orientation matters, while the purple curves compare the fitted direction at selected versus same-layer random heads to test whether head location matters. Both contrasts remain positive at $k=24$ in every setting, and full restoration adds further gain in several settings, indicating that $\hat d_h$ captures a shared component of the later write state.

\begin{table}[t]
\centering
\small
\setlength{\tabcolsep}{0pt}
\begin{tabular*}{\columnwidth}{@{\extracolsep{\fill}}llccc@{}}
\toprule
Model & Benchmark & \begin{tabular}[b]{@{}c@{}}Margin\\drop\end{tabular} & \begin{tabular}[b]{@{}c@{}}Over rand.\\write heads\end{tabular} & \begin{tabular}[b]{@{}c@{}}Over rand.\\look heads\end{tabular} \\
\midrule
Qwen3-VL & TVBench & $+1.17$ & $+1.14$ & $+1.09$ \\
Qwen3-VL & TempComp. & $+2.73$ & $+3.49$ & $+2.74$ \\
InternVL3.5 & TVBench & $+0.31$ & $+0.81$ & $+0.31$ \\
InternVL3.5 & TempComp. & $+0.49$ & $+0.98$ & $+0.49$ \\
\bottomrule
\end{tabular*}
\caption{Forward causal transmission into clean runs ($k=24$, both option layouts). Entries show the clean-margin drop at selected later write heads and gains over matched random write or look heads.}
\label{tab:transmission}
\end{table}

\paragraph{Look-induced changes transmit forward into clean runs.}
Repairing a perturbed run tests whether later write heads can restore a lost decision; the complementary test asks whether a look perturbation propagates forward through those same heads to disrupt a clean decision. To measure this forward effect directly, we record the mixed-value shift induced at each strictly later write head $h\in\mathcal{R}_{24}$ when the upstream look set is perturbed, $\Delta u_h = u_h^{\mathrm{pert}} - u_h^{\cln}$, and inject only this shift into an otherwise unperturbed clean run:
\begin{equation}
  u_h^{\mathrm{trans}} = u_h^{\cln} + \Delta u_h, \qquad h\in\mathcal{R}_{24}.
  \label{eq:forward-transmission}
\end{equation}
We measure the resulting clean-margin drop $L = D_{\cln} - D_{\mathrm{trans}}$ on Qwen3-VL and InternVL3.5, comparing the selected look and later write heads against matched controls that replace either the upstream look heads or the downstream write heads with same-layer random heads. As shown in Table~\ref{tab:transmission}, injecting look-induced shifts at the selected later write heads consistently weakens clean answers across all four settings and produces a substantially larger drop than either random-head control. The same pattern holds across both option layouts, establishing a direct forward link from upstream look heads to downstream write states.

%% file: sections/05_control.tex
\section{Write Heads Control Answers}
\label{sec:control}

The previous section recovered a component of the paired clean mixed value along each
frozen direction. Direct control makes a stronger test: the direction must change a
held-out answer without borrowing that video's clean mixed value. We therefore apply the
same direction-fitting rule to the frozen top-six write set $\mathcal{W}_6$, testing
whether frozen directions steer temporal answers, whether the effect is specific to
temporal order, and whether it follows event identity or the displayed option position.

\begin{figure}[t]
\centering
\includegraphics[width=.98\columnwidth]{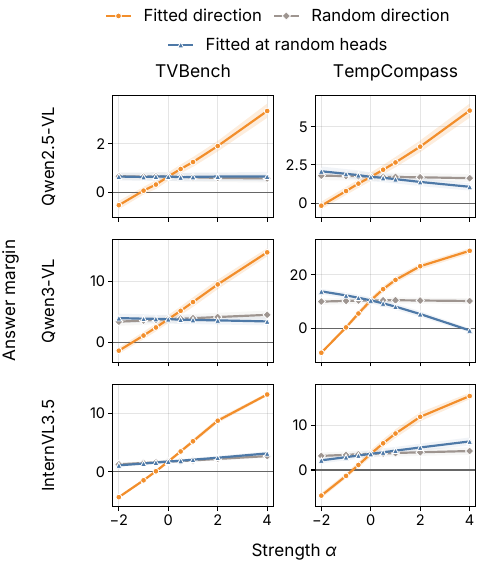}
\caption{Fixed write directions steer held-out temporal answers.
Curves compare the fitted direction at the frozen write set $\mathcal{W}_6$ with two controls:
a same-norm random direction at the same heads and the fitted direction at
same-layer random heads. Shading shows source-bootstrap $95\%$ intervals.}
\label{fig:control}
\end{figure}

\begin{figure*}[t]
\centering
\includegraphics[width=.985\textwidth]{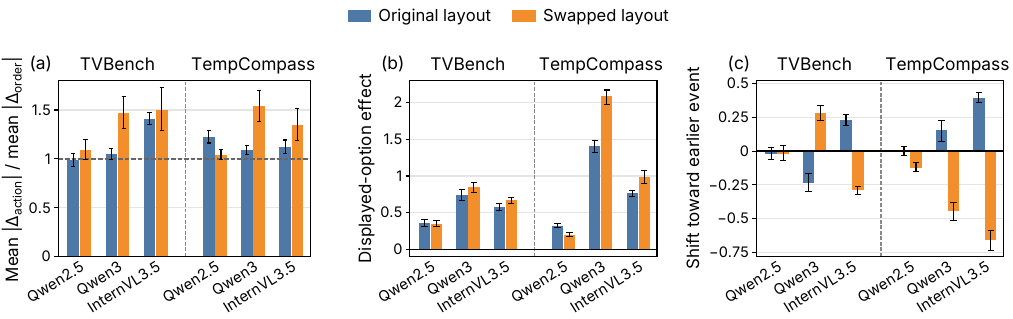}
\caption{Fitted write directions steer answers in displayed-option coordinates.
Blue uses the original option layout; orange swaps the two options while preserving
their meanings. (a) Ratio of mean absolute per-example action-recognition and
temporal-order margin changes; the dashed line indicates equal effects.
Values at or above one indicate comparable or larger action movements.
(b) Change in displayed-option margin at $\alpha=1$.
(c) The same change expressed by event identity, where positive values favor the
earlier event. Whiskers show source-bootstrap $95\%$ intervals.}
\label{fig:control-boundaries}
\end{figure*}

\paragraph{Fixed write directions change held-out answers.}
For each model, benchmark, answer rendering, and head $h\in\mathcal{W}_6$, we add the
frozen direction $d_h$ from Equation~\ref{eq:write-direction} directly to the clean mixed value:
\begin{equation}
  u_h^{(\alpha)}
  =
  u_h^{\cln}
  +
  \alpha d_h,
  \label{eq:fixed-write-steering}
\end{equation}
where $\alpha$ controls intervention strength ($\alpha=0$ leaves the run unchanged) and no held-out clean--corrupt difference is used. We compare the fitted direction against a same-norm random direction at the selected heads and the fitted direction at same-layer random heads. As shown in Figure~\ref{fig:control}, the fitted directions move the answer margin across zero in every model and benchmark across both option layouts. Same-norm random directions remain near baseline, while moving the fitted directions to random heads weakens or reverses the response.

\paragraph{Write directions act beyond temporal order alone.}
To test whether these directions act specifically on temporal order or on a broader answer preference, we apply each fitted direction to TempCompass action-recognition questions sharing the same answer format, which ask which action appears in the video rather than which occurs first. Figure~\ref{fig:control-boundaries}a compares the ratio of mean absolute per-example margin changes across the strength sweep, avoiding signed cancellation. Across models and benchmarks, ratios of action to temporal-order movement range from $0.98$ to $1.54$, showing that the fitted directions shift generic answer preference as strongly as temporal order and prompting a closer look at the coordinates they act in.

\begin{table}[t]
\centering
\small
\setlength{\tabcolsep}{0pt}
\begin{tabular*}{\columnwidth}{@{\extracolsep{\fill}}llcc@{}}
\toprule
Model & Benchmark & \begin{tabular}[b]{@{}c@{}}Direction from\\original layout\end{tabular} & \begin{tabular}[b]{@{}c@{}}Direction from\\swapped layout\end{tabular} \\
\midrule
Qwen3-VL & TVBench & $+2.75\!\to\!-2.23$ & $-3.98\!\to\!+3.29$ \\
Qwen3-VL & TempComp. & $+8.22\!\to\!-5.10$ & $-7.78\!\to\!+4.92$ \\
InternVL3.5 & TVBench & $+3.34\!\to\!-2.86$ & $-2.95\!\to\!+2.52$ \\
InternVL3.5 & TempComp. & $+4.41\!\to\!-3.41$ & $-3.62\!\to\!+3.12$ \\
\bottomrule
\end{tabular*}
\caption{Cross-layout transfer of fixed write directions on $\mathcal{W}_6$. Each entry shows the semantic slope on the same caption from the original layout to the swapped layout.}
\label{tab:cross-layout}
\end{table}

\paragraph{The directions use displayed-option coordinates.}
We next ask whether a write direction encodes event identity or follows the displayed option. When directions are fitted and evaluated under the same layout, Figure~\ref{fig:control-boundaries}b--c shows that they consistently push toward the same displayed option at $\alpha=1$, reversing sign in event-identity coordinates for Qwen3-VL and InternVL3.5. As a direct cross-layout test, we also apply each frozen write direction on $\mathcal{W}_6$ unchanged after swapping the two displayed options and measure the semantic slope $[D(+2)-D(-2)]/4$ for the same caption on paired held-out questions. As shown in Table~\ref{tab:cross-layout}, every fixed direction flips sign across the swap: directions from the original and swapped layouts exhibit symmetric reversals across Qwen3-VL and InternVL3.5 on both benchmarks, whereas random directions and random heads remain near zero. Together, Figure~\ref{fig:control-boundaries} and Table~\ref{tab:cross-layout} show that write directions act primarily through the current displayed-option mapping rather than event identity alone, which also accounts for their shared effect on action recognition.

\paragraph{The mechanism extends beyond paired frame reversal.}
Two focused checks test whether our findings depend on reversed local motion or gated pairs. First, because frame reversal also inverts within-action motion, we evaluate InternVL3.5 on intact-action composites where both events play forward. We compare composites that swap the two events while holding one event's temporal slot fixed against shifts that move both events together in the same order. Transferring look-head attention from swapped composites lowers the clean order margin by $1.73$ to $2.04$ on TVBench and $2.97$ to $3.39$ on TempCompass against near-zero random controls, whereas order-preserving shifts change it by at most $0.06$, confirming that look heads track event order beyond motion reversal. Second, to test ordinary inference without gating or reversed passes, we scale InternVL3.5's frozen write heads by $1.5\times$ on held-out original videos. This single-video edit raises TVBench accuracy from $67.87\%$ to $69.42\%$, compared with $67.41\%$ for random heads, and TempCompass accuracy from $84.52\%$ to $85.13\%$, versus $84.52\%$ for random heads, showing that these write heads participate in standard temporal inference.

%% file: sections/07_discussion.tex
\section{Conclusion and Discussion}
\label{sec:discussion}

Our results explain why a vision-language model can attend to the right event and still
answer incorrectly: locating temporal evidence is only the first half of the computation. Separating QK read and OV write pathways on
order-reversed video pairs exposes distinct look and write populations whose causal roles
generalize to held-out videos. Together, these populations form an
ordered pathway: look perturbations remain recoverable at strictly later write heads,
transmit forward through them to weaken clean answers, and culminate in fixed write
directions that steer held-out decisions through displayed-option coordinates.

More broadly, this two-stage account reframes how attention is interpreted in multimodal
models. Attention weights reveal where evidence is gathered, yet decisions depend on what
later heads carry forward and write into the residual state at the answer position.
Distinguishing QK selection from OV writing separates evidence routing from answer
formation, clarifying why attention maps can highlight the right event even when
downstream decisions still fail.

\paragraph{Limitations and outlook.}
Our experiments focus on pairwise temporal order in 4B--7B models under
reversal-responsive gating. Because the write stage operates mainly through a shared
displayed-option interface, turning these mechanistic findings into larger accuracy gains
or open-ended generation remains an open challenge. Extending pathway-level tracing to
larger models and longer multi-event videos is a natural next step toward understanding
how multimodal models turn perception into decisions.